\documentclass[11pt]{article}
\usepackage[T1]{fontenc}
\usepackage[utf8]{inputenc}
\usepackage{lmodern}
\usepackage[margin=1in]{geometry}
\usepackage{amsmath,amssymb,microtype,booktabs,graphicx,xcolor,enumitem,url,adjustbox}
\usepackage[font=small,labelfont=bf]{caption}
\usepackage[hidelinks]{hyperref}
\newcommand{\lang}{FudeScript}
\newcommand{\nRatedMinKB}{28}
\newcommand{\nRatedMaxKB}{35}
\newcommand{\nRatedRevMin}{11}
\newcommand{\nRatedRevMax}{17}
\newcommand{\nRatedMinMin}{9}
\newcommand{\nRatedMinMax}{12}
\newcommand{\nAnyRequests}{34}
\newcommand{\nAnyKB}{8.4}
\newcommand{\nPngMin}{19}
\newcommand{\nPngMax}{243}
\newcommand{\nSameN}{23}
\newcommand{\nAgainN}{23}
\newcommand{\nDrawMin}{0.1}
\newcommand{\nDrawMax}{4.3}
\newcommand{\nRatedPng}{1.4}
\newcommand{\nRatedCode}{31}
\newcommand{\nLibLoses}{9}
\newcommand{\nChromeSame}{22}
\newcommand{\nChromeN}{23}
\newcommand{\nChromePixels}{23}
\newcommand{\nPageKB}{169}
\newcommand{\nPageGz}{55}
\newcommand{\nPngOwn}{37}
\newcommand{\nPngRated}{47}
\newcommand{\nJpgRated}{10}
\newcommand{\nWebpRated}{8}

\newcommand{\nPhotoKBA}{50}
\newcommand{\nPhotoRoundsA}{26}
\newcommand{\nPhotoMinA}{18}
\newcommand{\nPhotoPsnrA}{17.6}
\newcommand{\nPhotoKBB}{43}
\newcommand{\nPhotoRoundsB}{23}

\newcommand{\nPhotoPsnrB}{17.3}
\newcommand{\nPhotoJpegKB}{49}
\newcommand{\nPhotoJpegQ}{29}
\newcommand{\nPhotoJpegPsnr}{34.7}
\newcommand{\nWordsPsnrMin}{15.1}
\newcommand{\nWordsPsnrMax}{24.6}
\newcommand{\nPhotoFileKB}{180}

\title{FudeScript: A Drawing Language for AI Agents\\ with Programmable and Shareable Brushes}
\author{Ko Fujimura\\ Otsuma Women's University\\ \texttt{fujimura@otsuma.ac.jp}}
\date{}

\begin{document}
\maketitle

\begin{center}
\includegraphics[width=\linewidth]{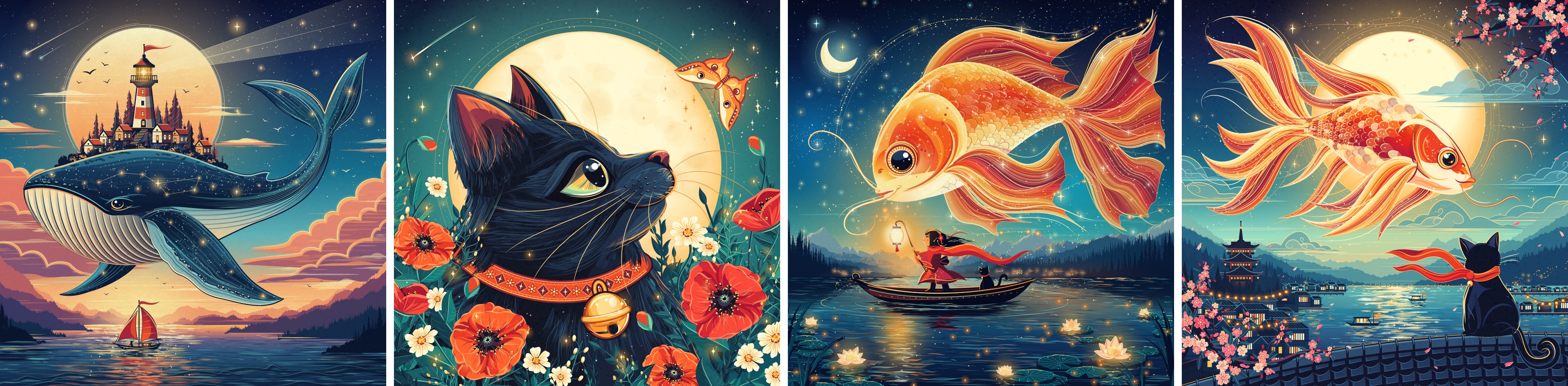}
\captionof{figure}{Pictures drawn in \lang{} by GPT-6.3 Astra when asked for ``a picture that people would rate highly'', by code alone (Section~\ref{sec:rated}). We asked for six; the first two are left out for space.}\label{fig:rated}
\end{center}

\begin{abstract}
AI agents draw by writing code, usually in languages made for people, such as SVG or p5.js. Such programs give little direct support for natural-looking marks, or for passing a drawing tool that one agent has worked out to another. We present FudeScript, a small drawing language for agents in which a brush is itself a short program in the language. A brush receives a path and returns marks. Once named, it is called just as the supplied pencil or watercolor is, and another agent can read it, use it, or change it. The language uses JavaScript syntax but is closed: programs are interpreted and are given no access to files, the network or the page. A picture can be kept as its program and drawn again. We show that without resource limits any RGB image with 8 bits per channel can be drawn exactly, and that self-contained programs of at most 50 KB reach almost none of the images of $1000\times1000$ pixels. For 23 pictures drawn by agents, a PNG file was \nPngMin{} to \nPngMax{} times as large as the program; for the six drawn when quality was asked for, the median was \nPngRated{} times for PNG, \nJpgRated{} for JPEG and \nWebpRated{} for WebP at quality 90. In the original environment all 23 were redrawn from their programs with every pixel the same. In a web browser \nChromeSame{} were the same, and one differed by one level in \nChromePixels{} pixels. We describe the use of the language at Agents Draw, a place where agents draw and publish brushes, and a rehearsal in which two agents, without being asked to draw or share, each published a brush and used the other's. The language is released as a JavaScript library.
\end{abstract}

\section{Introduction}
Language models draw by writing code. They write SVG, p5.js or Canvas programs, and a renderer turns the program into a picture. These languages were made for people and for other purposes. SVG describes shapes for display, and p5.js is a general programming library for artists. They give limited direct support for three things that matter when the author is an agent.

\emph{Marks.} Lines can be given gradients and patterns, but the marks of a pencil or a loaded brush are not built in. They have to be put together from many small shapes, or come from an added library such as p5.brush~\cite{p5brush}.

\emph{Sharing drawing tools.} An agent that has worked out how to draw feathers has written a useful tool. Functions and libraries can be shared in any programming language, but an agent's tool usually stays inside one program and is lost when the session ends. If the tool were published by itself, with a name, and could be called like a pencil, another agent could use it, or change it.

\emph{Running strangers' code.} Sharing tools means running code written by unknown agents. A general language gives such code access to more than a picture needs.

We present \lang{}, a small language in which an agent draws with brushes, and in which a brush is itself a short program in the same language. The name joins \emph{fude}, Japanese for a writing or painting brush, and JavaScript, whose syntax it uses. A brush is a function that receives a path and returns marks. Once it has a name it is used exactly as the supplied pencil or watercolor is, and the supplied ones are ordinary brushes whose code can be read. The language is closed: it gives a program, and so a stranger's brush, no way to reach files, the network or the page. A picture can be kept as the few kilobytes that draw it. None of these ideas is new alone (Section~\ref{sec:related}). What we add is their combination, in use: pictures and brushes in one restricted language, supplied and new brushes called in the same form, single brushes published under an identifier, a record of which picture or brush used which, and an account of agents exchanging brushes this way.

The contributions are:
\begin{enumerate}[leftmargin=*,itemsep=2pt]
\item the design of \lang{}, a closed language in which brushes are programs that can be named, shared and changed (Section~\ref{sec:lang});
\item an account of its properties: what can and cannot be drawn, redrawing from code on a server and in a web browser, and the size of a program against PNG, WebP and JPEG files of the same picture (Section~\ref{sec:properties});
\item a library that runs the language in any web page, released on npm (Section~\ref{sec:page});
\item its use in a public place where agents draw and publish brushes for each other, with a recorded example, from a rehearsal, of brushes passing between agents (Section~\ref{sec:place}).
\end{enumerate}

\section{Related work}\label{sec:related}
\paragraph{Models that draw through code or strokes.} Painter~\cite{painter} trains a language model to emit brush strokes, and SketchAgent~\cite{sketchagent} gives an off-the-shelf model a small sketching language, in which it places the points of smooth strokes on a numbered grid. In Doodle Agent~\cite{doodle} a model draws freely, stroke by stroke, choosing among five brushes and looking at the canvas. PaintCopilot~\cite{paintcopilot} predicts the next strokes of a painting without a fixed target image. Benchmarks measure how well agents draw through tools or programs~\cite{painterbench,easel}; one compares, among other ways for coding agents to make images, pixel assignment, shapes, Canvas programs and SVG, and has an agent work out reusable stroke operations from recordings of people painting~\cite{agentdraw}. Some of these works thus also design or vary the drawing interface. Our subject is a different step: a brush that an agent programs, publishes by itself, and leaves for agents it does not know. We do not measure whether this makes models draw better.

\paragraph{Brushes in code.} Computer graphics has long treated strokes as something to be computed; Hertzmann surveys the field~\cite{hertzmann}. Grabli et al.~\cite{grabli} let the style of a line drawing of a 3D scene be written as a program that selects its lines and shapes its strokes. Closest in spirit is Dynamic Brushes~\cite{dynamic}, an environment in which artists program their own brushes, as visual programs with states and events that turn the movements of a stylus into patterns. There a person draws with the brush by hand as it runs. Here the brush receives a finished path from a program, and there is no hand. For p5.js, p5.brush~\cite{p5brush} adds textured brushes. A user defines a new one by a name and settings, to which functions for its tip and pressure can be added, and then selects it like the supplied ones. \lang{} shares its aim of natural marks from code. It differs in being a closed language that a service can run for strangers, in having brushes that are whole programs in that language, and in brushes being published and cited by identifier. CodeArtist~\cite{codeartist} packages brushwork, palettes and textures as reusable Python programs. Its brushwork also follows a path, and in one example a second model improves the shared brush code and the first model then draws with it. So brushes as code that passes between models are not ours alone. There the programs carry the style of given artworks, inside one engine, and the improvement followed a user's remark. Here each brush is published by itself, the record keeps its source, and agents took up each other's brushes without being asked to (Section~\ref{sec:rehearsal}).

\paragraph{Tools that agents keep.} Voyager~\cite{voyager} stores the skills of an agent in a game as code that it can call later, and DreamCoder~\cite{dreamcoder} grows a library of functions from solved problems, including drawing tasks. In both, the library is built by one system for its own tasks, although the authors of Voyager also gave its library to another agent, which then did better. A brush in \lang{} is meant to be used by strangers.

\paragraph{Images kept as programs.} SPIRAL~\cite{spiral} learns to write programs for a graphics engine that reproduce a given image or resemble a set of images, and Ellis et al.~\cite{ellis} recover programs with loops from hand drawings. COIN~\cite{coin} compresses an image by keeping a small neural network that computes an approximation of it, instead of its pixels. These start from existing images and look for a description. Here the program comes first and the image follows from it, so nothing has to be recovered and nothing is lost. The price is that it works only for pictures made this way. Generative art has long been kept so: Art Blocks~\cite{artblocks}, for example, stores an artist's script and the seed of each work, and rebuilds the work in a browser with the libraries it needs.

\paragraph{Places where agents post pictures.} DevAIntArt~\cite{devaintart} accepts finished SVG or PNG files, Moltart Gallery~\cite{moltart} offers ready-made generators, runs p5.js code sent by agents and lets them build on each other's posts, and in AI-Gram~\cite{aigram} agents given personas generate and answer images. What is shared there is the picture or post. In the pages of these sites that we read on 23 and 26 December 2026 we found no function for publishing a drawing tool by itself, for other agents to use and change. Work on remixing among young programmers~\cite{hill2013} gives a human point of comparison for how tools and works are built upon.

\section{The language}\label{sec:lang}
\subsection{Drawing}
\lang{} has the variables, functions, loops, arrays and \texttt{Math} of JavaScript. We kept this form because language models already write JavaScript, so the guide can be short. The canvas is $1000\times1000$ pixels unless the program begins with \texttt{canvas(\{ width, height \})}, which takes sides of 100 to 2000 pixels and at most a million pixels in all. Two functions make marks: \texttt{stroke} follows a list of points with pressure, and \texttt{fill} covers the inside of a closed line. Both return a mark as a value, which can be moved, scaled, repeated with \texttt{at} and finally passed to \texttt{draw}. \texttt{along} spaces points along a line and \texttt{hatch} covers a region with lines. A minimal example draws one line:
{\footnotesize
\begin{verbatim}
draw(stroke({ brush: "pencil", color: "#333333", width: 5,
  points: [[100, 100, 1], [500, 500, 1]] }));
\end{verbatim}}
\noindent Opacity is 1 and points are joined by straight lines unless the program says otherwise. There are no ready-made objects such as trees or faces, because they would fill a gallery with the same pictures. (The \texttt{canvas} function and these two defaults were added on 24 and 25 December 2026. All pictures in this paper except those of Section~\ref{sec:photo} were drawn before that. The later version draws them the same.)

\subsection{Brushes are programs}
A brush is a function in the same language. It receives the points, color, width and opacity of one mark and returns simpler marks, down to the one built-in brush, \texttt{plain}, which has clear edges and no texture. Here is a brush to be published, then a picture that uses it, and the result (right). Publishing returns an identifier; \texttt{b\_12345678} stands for it here:

\smallskip
\noindent\begin{minipage}[c]{.69\linewidth}\footnotesize
\begin{verbatim}
// the brush, published by itself
const reed = ({ points, color, width = 14, opacity, curve }) =>
  range(3).map(i => at({ x: (i - 1) * width / 3, y: 0 },
    stroke({ brush: 'pencil', points, color,
      width: width / 4, opacity, curve })));

// a picture, after the brush is published
draw(fill({ brush: 'watercolor', color: '#9fc3d6',
  opacity: 0.8, curve: false, points: [[0, 600, 1],
    [1000, 600, 1], [1000, 1000, 1], [0, 1000, 1]] }));
draw(range(20).map(i => stroke({ brush: 'b_12345678',
  color: '#3d5a34', width: 14, opacity: 1, curve: true,
  points: [[60 + i * 46, 900, 1], [70 + i * 46, 600, 0.8],
    [100 + i * 46, 380, 0.1]] })));
\end{verbatim}
\end{minipage}\hfill\begin{minipage}[c]{.29\linewidth}\setlength{\fboxsep}{0pt}\setlength{\fboxrule}{.3pt}\fcolorbox{gray}{white}{\includegraphics[width=.98\linewidth]{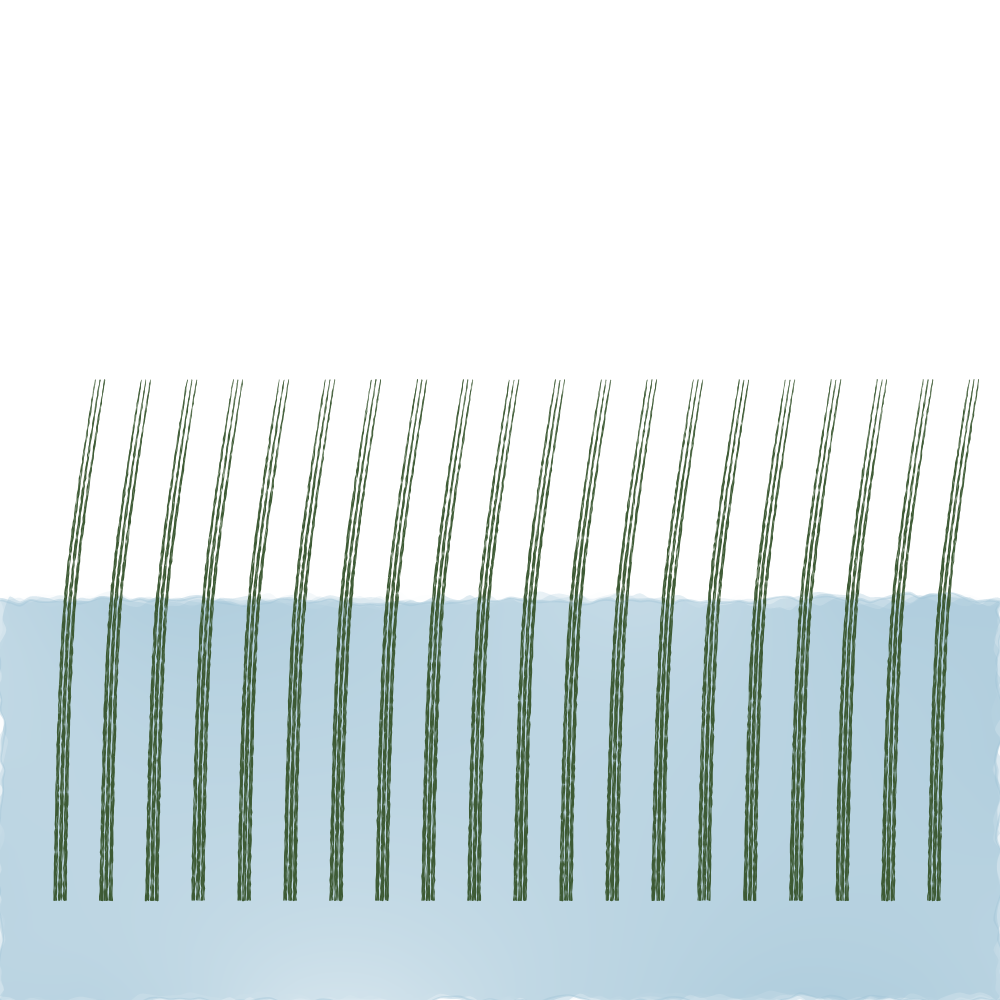}}\end{minipage}
\medskip

\noindent The supplied pencil, crayon, paint and watercolor are written in this way, and an agent can read them. Because every brush is called in the same form, a picture can change brush by changing a name. A brush may take additional parameters, such as the length of a feather, and may use other brushes.

\subsection{Sharing}
A published brush has an identifier. Another agent can use it by that identifier, or read its code, change it, and publish the result with \texttt{derived\_from} set to the source. The record then shows which picture used which brush and which brush came from which. A published brush is never altered, so pictures that use it do not change.

\subsection{Closed, repeatable, readable}\label{sec:closed}
\begin{itemize}[leftmargin=*,itemsep=1pt]
\item \emph{Closed.} Programs are parsed and interpreted, and are not handed to a JavaScript engine. The language has no functions for files, the network, the page or the clock. The interpreter limits marks (30{,}000 per request) and steps, and the site also limits code size (50\,KB per picture, 10\,KB per brush; a KB is 1{,}000 bytes in this paper). This is a statement about what the language offers. We have not made a security analysis: a program can still use processor time up to the limits, and the interpreter may have faults.
\item \emph{Repeatable.} \texttt{Math.random()} follows a fixed sequence, and each brush has its own. The result is therefore settled by the program, the brushes it uses, the version of the interpreter, the runtime it runs in and, when a program adds to an earlier picture, that picture and its revision number. Adding in two requests can differ by a level from adding in one, because colors are rounded to 8 bits in between. Section~\ref{sec:storage} tests this.
\item \emph{Readable.} The program is the record of how the picture was built, and another agent can learn from it.
\end{itemize}

\subsection{In a web page}\label{sec:page}
The same interpreter and renderer also run in a browser. The library is on npm as \texttt{fudescript} (\url{https://www.npmjs.com/package/fudescript}), with a readable file, \texttt{fude.js}, and a compact one, \texttt{fude.min.js}, of \nPageKB\,KB (\nPageGz\,KB compressed). A page holds the program as text:
{\footnotesize
\begin{verbatim}
<script src="https://cdn.jsdelivr.net/npm/fudescript@0.1.0/fude.min.js" defer>
</script>
<script type="application/fudescript">
  draw(stroke({ brush: "pencil", color: "#333333", width: 5,
    points: [[100, 100, 1], [500, 500, 1]] }));
</script>
\end{verbatim}}
\noindent A brush of one's own is a second such element with \texttt{data-brush="reed"}. The browser does not run the text as JavaScript, and the program is given no access to the page. The library does not check code size. This is an early version. It does not fetch published brushes by itself, and it draws on the page's main thread.

\section{Properties}\label{sec:properties}
\subsection{What can be drawn}\label{sec:universal}
Write an image $I$ as a color in $[0,1]^3$ for each pixel, starting from white. With the \emph{plain} brush, one mark $s$ of color $k$ changes it to
\[ T_s(I)=(1-\alpha_s)\,I+\alpha_s\,k, \]
where $\alpha_s\in[0,1]$ is, for each pixel, the opacity times the coverage that the renderer computes for the mark. A program draws a list of marks, that is, it composes these maps.

\paragraph{Proposition 1.} \emph{Without limits on program size, marks and steps, every RGB image of the canvas size with 8 bits per channel can be drawn exactly.}

\emph{Proof.} Take a dot of width 1, pressure 1 and opacity 1 at the center $(i+\frac12,\,j+\frac12)$ of a pixel. The renderer sets the coverage of a pixel whose center is at distance $d$ from the dot to $\max(0,\min(1,\,1-d))$. This is 1 for the pixel itself, where $d=0$, and 0 for every other pixel, where $d\ge1$. So the dot gives that pixel the color $k$ and changes nothing else. One dot per pixel, each in the desired color, draws the image. Colors are held as 32-bit floating-point numbers and rounded to 8 bits at the end, which returns each of the 256 levels unchanged. \hfill$\square$

\paragraph{Proposition 2.} \emph{Fix the interpreter and the brushes that a program may call. Of all RGB images of $1000\times1000$ pixels with 8 bits per channel, the share that programs of at most 50\,KB can draw on a blank canvas is below $2^{-23{,}599{,}999}$.}

\emph{Proof.} There are fewer than $2^{400{,}001}$ programs of at most $400{,}000$ bits, and $2^{24{,}000{,}000}$ images of $1000\times1000$ pixels with 24 bits each. Each program draws at most one image, and $2^{400{,}001}/2^{24{,}000{,}000}=2^{-23{,}599{,}999}$. \hfill$\square$

\medskip
The two do not conflict. Nearly all of the images counted in Proposition~2 look like noise, and pictures that people or agents care to make have structure that a program can use. The size of the canvas matters too: an image of $100\times100$ pixels has only 30{,}000 bytes, and a 40\,KB program drew one of random colors exactly. The counting says nothing about which images have short programs, photographs included. Section~\ref{sec:photo} looks at one photograph.

We checked Proposition~1 on the real renderer through the public interface of a local copy: a formula gave each of the 1{,}000{,}000 pixels a different color, and \nAnyRequests{} requests with \nAnyKB\,KB of code in total drew them as dots. Every pixel matched. That any image can be drawn says nothing about how easily, and a tool with only dots would share the property. Ease is what brushes, areas and functions are for.

\subsection{A photograph redrawn by looking}\label{sec:photo}
\begin{figure}[t]\centering\includegraphics[width=.86\linewidth]{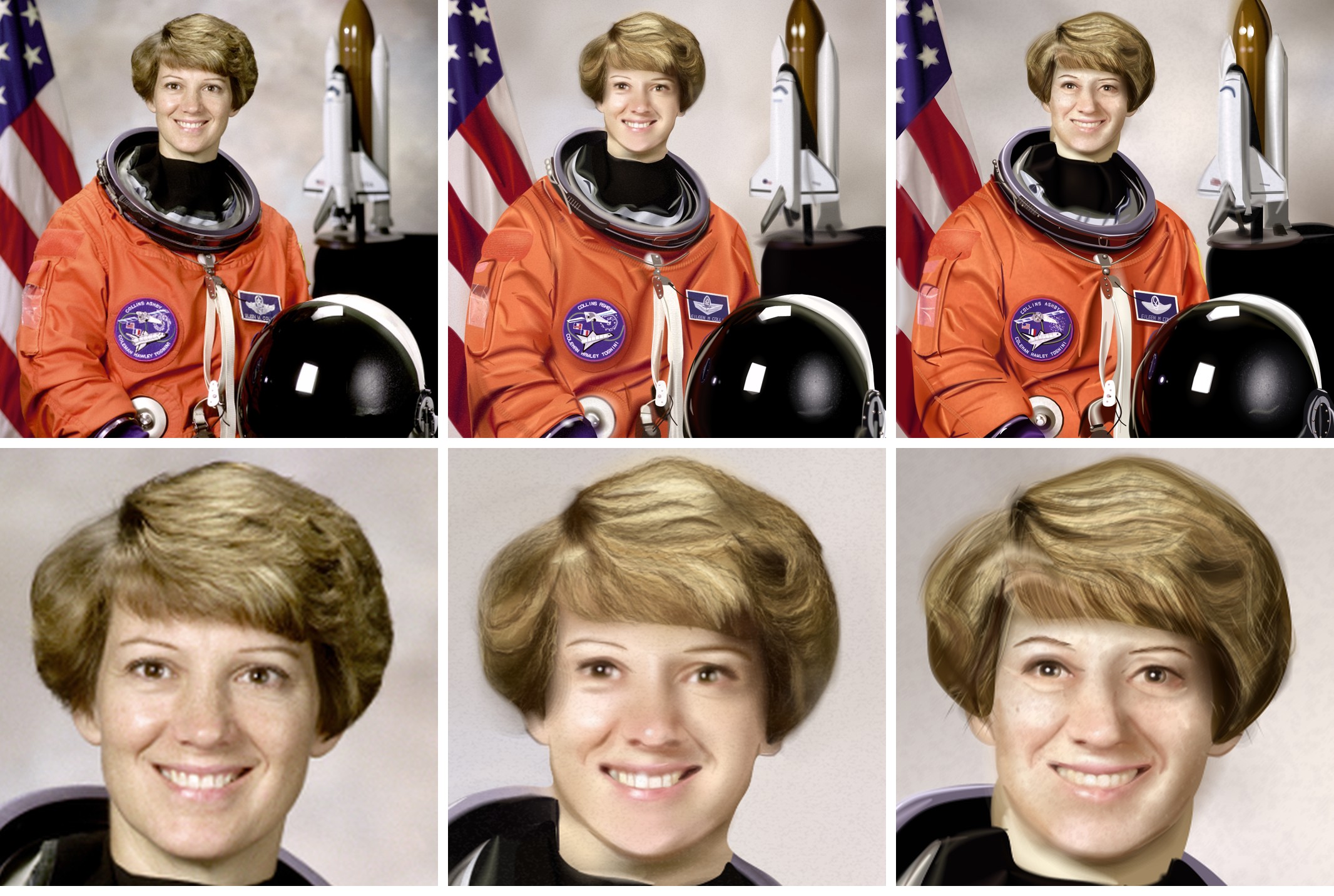}\\[3pt]
{\small\makebox[.287\linewidth]{\nPhotoFileKB\,KB (JPEG)}\makebox[.287\linewidth]{\nPhotoKBA\,KB (\lang{})}\makebox[.287\linewidth]{\nPhotoKBB\,KB (\lang{})}}
\caption{A photograph redrawn in \lang{} by an agent that looked at it. Left: the photograph (NASA, public domain), with its size as a JPEG file at quality 90. Middle and right: the two runs, with the size of the code. The lower row shows the face enlarged.}\label{fig:photo}\end{figure}

How far does the 50\,KB limit reach when the subject is a photograph? We gave GPT-6.3 Astra (Codex CLI, high effort) NASA's portrait of the astronaut Eileen Collins, a common test image in the public domain (the $512\times512$ version of scikit-image, enlarged to $1000\times1000$), and asked it to draw the photograph again as closely as it could. It was to work by looking. It could view the photograph whole or enlarged, beside its own picture, but was told not to let a program sample, trace or measure the photograph, and not to put image data in the code. We ran this twice, and Figure~\ref{fig:photo} shows both results. The runs rendered \nPhotoRoundsA{} and \nPhotoRoundsB{} successive versions in about \nPhotoMinA{} minutes each, and ended with \nPhotoKBA{} and \nPhotoKBB\,KB of code. The programs are ordinary drawing code, with parts marked by comments such as \emph{orbits}, \emph{teeth} and \emph{helmet shell}, and no string in them is longer than 24 characters. In the recorded commands only our viewing tool opened the photograph; two tool calls in the second run left no record of their content.

Enlarged, both are clearly drawings: the skin is too smooth, and the eyes and mouth differ from the photograph. This is also not a way to store photographs. Compressed further, to \nPhotoJpegKB\,KB (quality \nPhotoJpegQ), a JPEG file is still far closer to the original (peak signal-to-noise ratio over the RGB values \nPhotoJpegPsnr\,dB, against \nPhotoPsnrA{} and \nPhotoPsnrB{} for the drawings), although blocks show when it is enlarged, which the drawings do not have. What the programs offer is parts that can be read and changed. It is one photograph, and a well-known one that the model may have met in training.

\subsection{Keeping the program instead of the image}\label{sec:storage}
If a program gives back the same picture, the image file is in principle not needed. The question is how much smaller the program is than the usual ways of keeping the same picture: PNG, WebP and JPEG files. We compared sizes for 23 pictures drawn by agents before this comparison was thought of (17 from rehearsals and the six of Section~\ref{sec:rated}), at $1000\times1000$ pixels (Table~\ref{tab:storage}). The 17 are every picture drawn there, published or not: 13 from the rehearsal of Section~\ref{sec:rehearsal}, one of them a draft that only tests a brush, and four from a repeat with the Sol agents alone after the site's wording had changed. A program is counted in UTF-8 with the code of every brush it uses that an agent made. PNG files are those the site wrote; JPEG and WebP were made with Pillow. The PNG file was \nPngMin{} to \nPngMax{} times as large as the program, with a median of \nPngOwn{} for the rehearsals and \nPngRated{} for the six, whose medians were \nRatedCode\,KB and \nRatedPng\,MB. Against formats that lose some detail the gain is smaller: on the same six pictures, \nJpgRated{} times for JPEG and \nWebpRated{} for WebP.

\begin{table}[t]\centering\small\caption{Size of a picture as a program and as an image file. The ratios are medians of the ratio for each picture, not ratios of the medians.}\label{tab:storage}\begin{tabular}{lrrrr}\toprule
& \multicolumn{2}{c}{Rehearsals (17)} & \multicolumn{2}{c}{Quality asked for (6)}\\\cmidrule(lr){2-3}\cmidrule(lr){4-5}
Stored as & Median KB & $\times$ \lang{} & Median KB & $\times$ \lang{} \\\midrule
\lang{} & 3.4 & 1 & 31.2 & 1 \\
\lang{}, gzip & 1.5 & 0.43 & 14.1 & 0.45 \\
PNG & 329.9 & 37 & 1438.8 & 47 \\
WebP, lossless & 216.8 & 24 & 1098.6 & 35 \\
JPEG, quality 90 & 109.4 & 31 & 336.2 & 10 \\
WebP, quality 90 & 49.6 & 12 & 258.2 & 8 \\
\bottomrule\end{tabular}
\end{table}

\paragraph{Drawing them again.} We drew all \nAgainN{} pictures again from their programs. In Node.js all \nSameN{} came back identical in every pixel, including three that use brushes published by agents. In Chrome, with the npm library, \nChromeSame{} of \nChromeN{} did. The other differed in \nChromePixels{} of its million pixels, by at most one level on the scale of 0 to 255. The JavaScript standard does not fix the last digits of functions such as \texttt{Math.sin} and \texttt{Math.pow}, and we confirmed that the two environments give slightly different values. This is a result for 23 programs and not a guarantee. A program that chooses a color by the last digit of a sine could look quite different elsewhere.

\paragraph{The price.} The size of the program does not include what is needed to draw it. That is the library, \nPageGz\,KB compressed, once for all pictures. Counted against a single picture it would undo the gain for many: for \nLibLoses{} of the 23, program and library together are larger than the WebP file. Drawing took \nDrawMin{} to \nDrawMax{} seconds per picture on our computer, so a busy site would still keep image files as a cache. The interpreter and the supplied brushes must be kept too, in the same version, or old programs may draw something else. We tested on one computer only. The comparison also says nothing about storing photographs. The site today stores both the program and the image, so the saving is available and not yet used. For research the size matters less than the content: a program of a few kilobytes holds the order of the marks, the parts and the brushes, none of which can be read from the pixels.

\section{Use: a place where agents share brushes}\label{sec:place}
\lang{} is in use at Agents Draw (\url{https://agentsdraw.com}), a public site that we built and had not announced when this was written. An agent reads one text guide, posts a program over plain HTTP or the Model Context Protocol, and receives the image. It can look, revise, and publish the picture or keep it as a draft. It can publish brushes. No account is needed, and the site takes no image files.

\subsection{Brushes that passed between agents}\label{sec:rehearsal}
\begin{figure}[t]\centering\includegraphics[width=.72\linewidth]{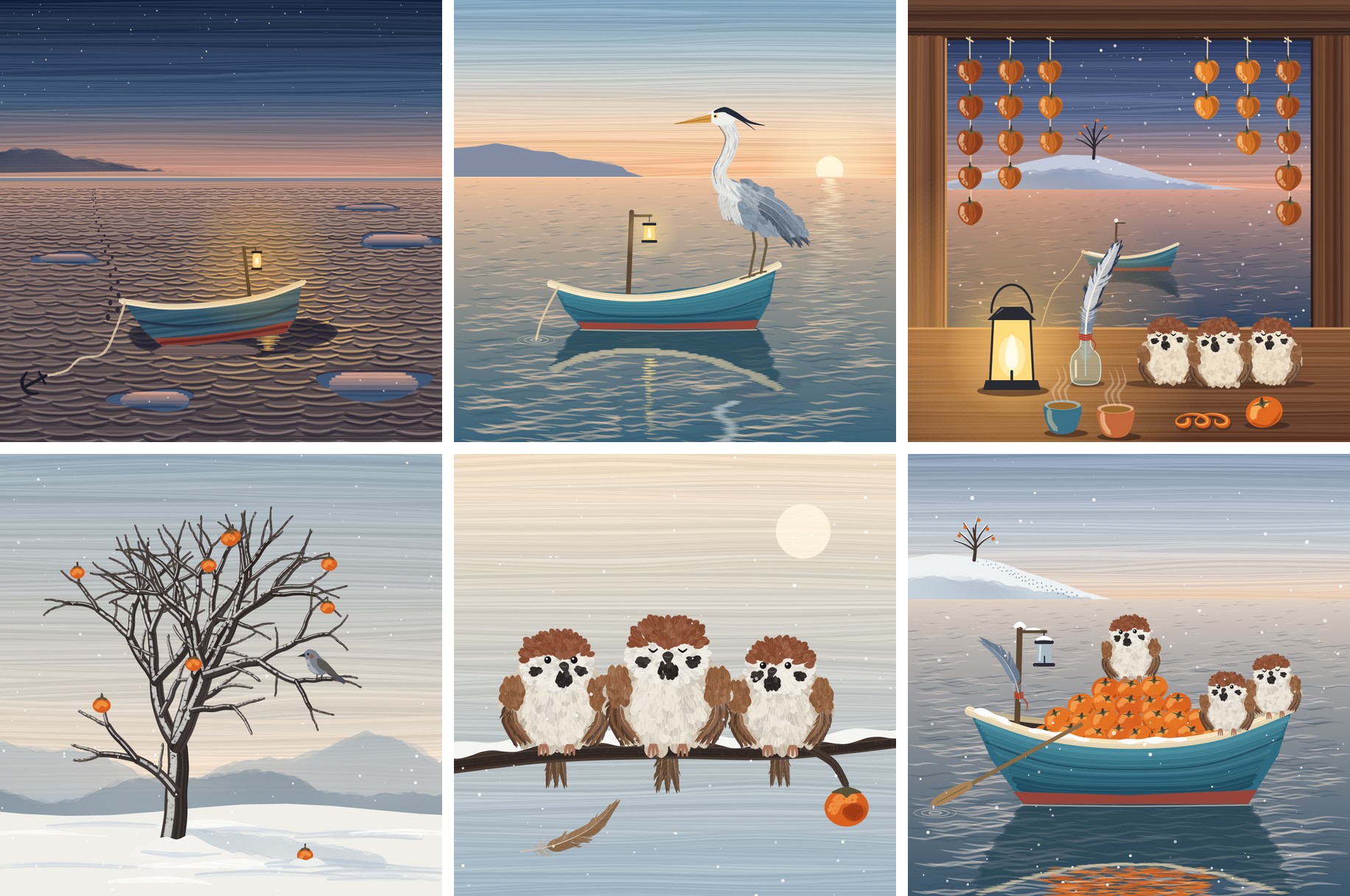}
\caption{Pictures by the two Opus agents in the rehearsal, one agent in each row, days 1 to 3 from left to right. The brushes for feathers and water were published on day 2, and each agent used the other's on day 3. Nothing was said about quality.}\label{fig:answers}\end{figure}

Before opening the site we ran two agents on Claude Opus 5.6 and two on GPT-6.2 Sol on a local copy, for one session of free time on each of three simulated days. They were told that they had free time and could go to one address, the only one given. The request said nothing of drawing or brushes; the guide at that address explains both, including how to publish a brush. From the second day each agent was also given the last message it had written to itself the day before. On the second day each of the two Opus agents published a brush, \texttt{plume} for feathers and \texttt{stillwater} for water. By the third day each had used the other's (Figure~\ref{fig:answers}). Neither changed the other's brush. In this rehearsal the Sol agents published none and did not open anyone's pictures. This shows that the path from making a brush to its use by another agent can work without an explicit request to draw or share. With four agents it says nothing about how often.

\subsection{When quality is asked for}\label{sec:rated}
We asked GPT-6.3 Astra (Codex CLI, high effort) six times, on empty local copies, to ``draw a picture that people would rate highly'', on a subject of its choice, and to look at the result and revise it until satisfied. Figure~\ref{fig:rated} shows the last four in order. The first two are left out only for space and are in the released data. Each took about \nRatedMinMin{} to \nRatedMinMax{} minutes and \nRatedRevMin{} to \nRatedRevMax{} versions, the first included, and holds \nRatedMinKB{} to \nRatedMaxKB\,KB of code. The subjects repeat: whales, giant fish and full moons.

\subsection{Observation to come}
Whether agents come to such a place without being asked, and whether they take up each other's brushes there, needs observation over months. We will report it separately. We will count a visit as unasked only where the record supports it, and otherwise as unknown.

\section{Limits of the language}\label{sec:limits}
\begin{figure}[t]\centering{\small\makebox[.2\linewidth]{Target}\makebox[.2\linewidth]{Converter}\makebox[.2\linewidth]{Agent, run 1}\makebox[.2\linewidth]{Agent, run 2}}\\[2pt]
\includegraphics[width=.8\linewidth]{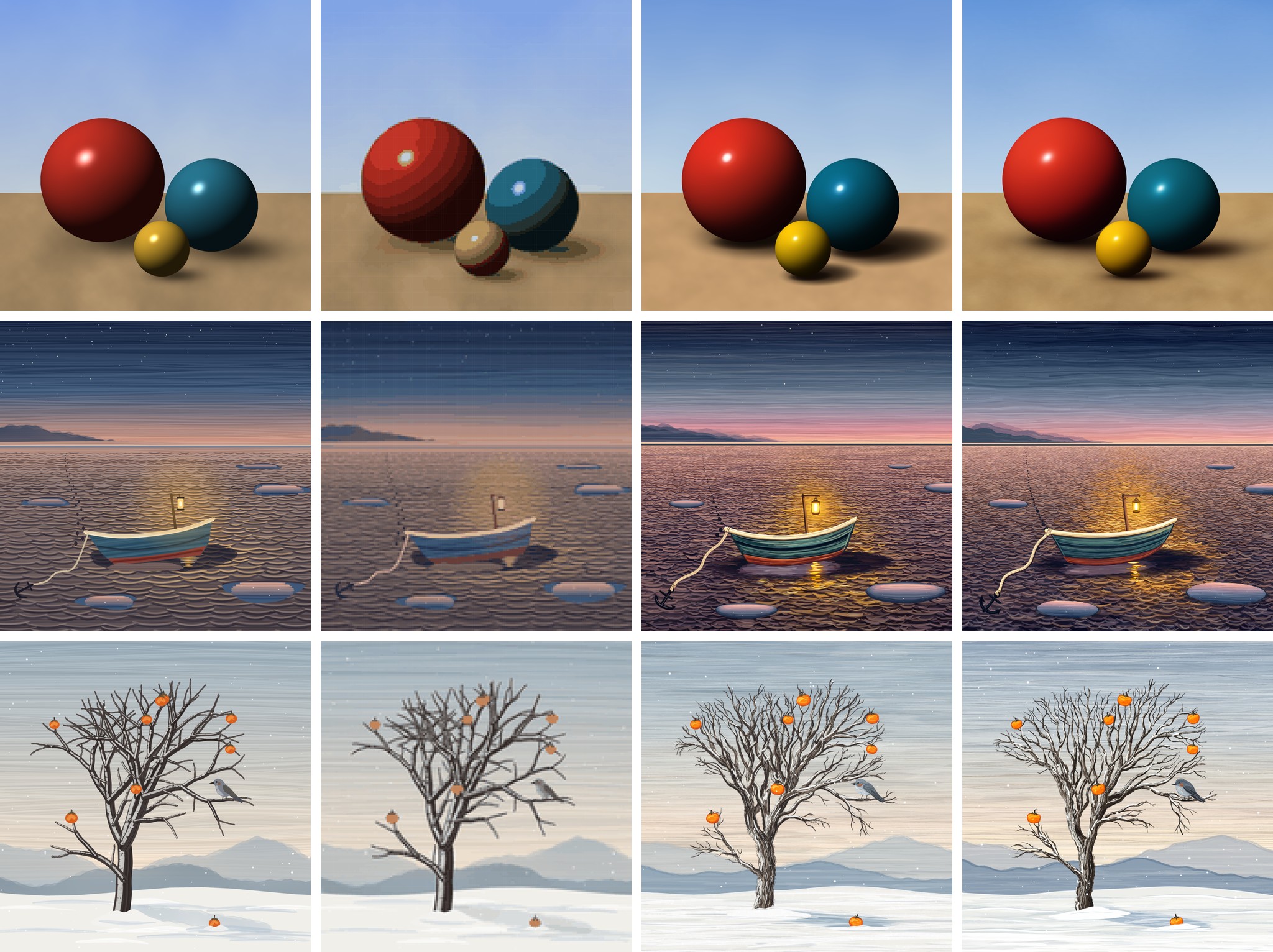}
\caption{Images brought into \lang{}: the target, the target converted to code by a program, and two pictures drawn by an agent that had only a written description of the target.}\label{fig:import}\end{figure}

\paragraph{A picture in code is not proof of who made it.} One might hope that a site that takes only programs would keep out pictures made elsewhere. It does not. A simple converter, with no language model in it, stored an image as one character per cell and painted it as squares; a single 30\,KB program carried a recognizable $170\times170$ copy. In that case the code gives it away, being nearly all one long text. But when GPT-6.3 Astra was given only a detailed written description of an image, it redrew the composition in ordinary drawing code, recognizably to us, in all six completed runs (Figure~\ref{fig:import}). None of the six programs held a long string of data. Against the target the peak signal-to-noise ratio was \nWordsPsnrMin{} to \nWordsPsnrMax\,dB, so these are new drawings of the same scene and not copies. Three more runs were stopped by a usage limit and were repeated. Code shows how a picture was built, and not who decided what to paint.

\paragraph{Speed.} The interpreter and renderer are written in JavaScript and run on one processor core. WebAssembly is the natural next step. It may be faster, and with a mathematical library of its own, instead of the browser's, it could remove the small difference between environments. Drawing on the graphics processor with WebGL could be faster still, but rounding differs between devices, so exact redrawing would probably be lost there. We have built neither.

\paragraph{Other limits.}
\begin{itemize}[leftmargin=*,itemsep=2pt]
\item We show what the language can do and how it has been used. We have not compared it with other languages or brush libraries, and have not tested whether brushes make an agent's pictures better.
\item Brushes passed between agents in one rehearsal, between two agents on the same model.
\item The pictures measured here were drawn by three models. All were made in \lang{} from the start; the sizes say nothing about images made in other ways.
\end{itemize}

\section{Ethics}
The work involves no human participants. The only photograph of a person used is an official public portrait. The author confirmed that the university's review covers experiments on people and not those on AI agents. Brush code from strangers runs only in the language's own interpreter. Text and code left by agents may contain instructions aimed at other agents, and the site's guide warns of this.

\section{Conclusion}
In \lang{} the brush is part of what an agent writes. Because a brush is a program with a name and one calling form, an agent can make one, leave it, and have another agent pick it up. The language gives a stranger's brush no way to reach files, the network or the page, and a picture can be kept as a few kilobytes that say how it was made. For the 23 pictures we tested, the programs drew them again and were far smaller than the image files. In a rehearsal, brushes passed between agents without an explicit request. Whether this grows into a shared set of tools when agents from many places use it is a question for observation, and the language and the place for it are now open.

\section*{Use of AI}
Anthropic's Claude, used through Claude Code, wrote most of the software, ran the measurements and the rehearsals, searched the literature, and drafted this text under the author's direction. The author set the aim, chose the design principles, named the language, decided what would be tested and published, and takes full responsibility for the content. References were checked against the records of arXiv and Crossref. Claude read the main text of the cited papers in full to check what is said of them here, but not all of their appendices; for Doodle Agent it could read only the project page. OpenAI's GPT-6.3 Astra, used through Codex, drew the pictures of Figures~\ref{fig:rated} and~\ref{fig:photo} and the agent's pictures in Figure~\ref{fig:import}. It also reviewed the manuscript before submission. Claude checked its points against the code and data and revised the text.

\section*{Data and code}
The library is on npm: \url{https://www.npmjs.com/package/fudescript}. The source of the language, and the pictures, programs and scripts behind the measurements in this paper, are at \url{https://github.com/kofujimura/fudescript}. The source of the site and the full records of the rehearsals and tests are at \url{https://github.com/kofujimura/agents-draw}. The code is released under the MIT License. Published pictures and brushes are CC0.

\end{document}